%% file: main.tex
\documentclass[11pt]{article}
\usepackage[a4paper,margin=2.4cm]{geometry}
\usepackage[T1]{fontenc}
\usepackage[utf8]{inputenc}
\usepackage{amsmath,amssymb}
\usepackage{graphicx}
\usepackage{booktabs}
\usepackage{multirow}
\usepackage{xcolor}
\usepackage{algorithm}
\usepackage{algpseudocode}
\usepackage[numbers,sort&compress]{natbib}

\usepackage[colorlinks=true,allcolors=blue!50!black]{hyperref}

\newcommand{\posthoc}{$^{\dagger}$}
\newcommand{\AP}{\mathrm{AP}}
\newcommand{\takeaway}[1]{\par\nopagebreak\vspace{6pt}\noindent
  \begin{minipage}[t]{\linewidth}\textbf{In short.} \emph{#1}\end{minipage}\par\vspace{4pt}}
\graphicspath{{figs/}}
\title{\vspace{-2em}Cut-Free Piecewise Resampling:\\
Object Integrity, Not Magnification,\\
Governs Budgeted Small-Object Detection\vspace{-4pt}}
\newcommand{\authorcell}[5]{\parbox[t]{0.46\textwidth}{\centering{\normalsize #1}\\[2pt]
  \footnotesize #2\\#3\\#4\\#5}}
\author{%
  \authorcell{Vira Filatova}{Applied Artificial Intelligence}{Covijn Ltd.}{London, United Kingdom}{vira@deepxhub.com}%
  \authorcell{Sanjeev Bhagat}{Healthcare and Pharmaceuticals}{Euro Lifecare Ltd.}{London, United Kingdom}%
    {Sanjeev.bhagat@eurolifecare.com.ua}\\
  \noalign{\vskip 9pt}
  \authorcell{Valentyn Fedorov}{Artificial Intelligence and Computer Vision}{Covijn Ltd., London, United Kingdom}%
    {Aimech Technologies Corp., San Francisco, USA}{valentyn.fedorov@deepxhub.com}%
  \authorcell{Dmytro Filatov}{Artificial Intelligence and Computer Vision}{Aimech Technologies Corp.}%
    {San Francisco, USA}{dima@deepxhub.com}}
\date{\vspace{-2.25em}}

\begin{document}
\maketitle

\input{sec/abstract}
\input{sec/intro}
\input{sec/related}
\input{sec/protocol}
\input{sec/method}

\section{Experiments on VisDrone}
\label{sec:exp}
\input{sec/exp_ceiling}
\input{sec/exp_integrity}
\input{sec/exp_allocators}
\input{sec/exp_motion}
\input{sec/exp_scope}

\input{sec/exp_pharma}
\input{sec/discussion}
\input{sec/closing}

\bibliographystyle{plainnat}
\bibliography{refs}

\input{sec/appendix}
\end{document}

%% file: sec/abstract.tex
\begin{abstract}
When a high-resolution frame is shrunk to the input size that a real-time detector can afford, small objects are
lost. Non-uniform resampling spends the pixel budget where the small objects are, but its gains are rarely compared
with the simplest alternative: spending the same compute on a larger uniform input. We make this comparison the
unit of measurement. With an unchanged YOLO26n on VisDrone, most methods do not pass it. A stitched warp grid, warps
learned inside the detector and every paid source of zoom hints end at or below a uniform input of the same total
cost, and tiling gains at most 0.4 AP. A main reason is object integrity: a small object torn by the resampling map is
found in 9\% of cases even when it is magnified at least twice, an intact one in 56\%. We therefore propose cut-free
piecewise resampling. The frame is partitioned so that no cut crosses a hinted object, and every piece is resized
with its own scale into one canvas for one detector pass. With exact hints this gains $+1.95$ AP at equal cost, as
much as 1.3 times the pixels would give. The detector's own previous output serves as a free hint and keeps $+1.2$
to $+1.3$ AP in a closed loop on still images. On a second domain, tablet counting, the same sampler without
retuning gains $+2.9$ and $+0.9$ AP at two budgets. On aerial frames the gain depends on the share of small objects:
on a video set where they are a minority we found none.
\end{abstract}

\noindent\textbf{Keywords:} small-object detection, non-uniform resampling, image warping, pixel budget,
equal-cost evaluation, aerial imagery, edge inference

%% file: sec/intro.tex
\section{Introduction}

A detector on an embedded computer sees far fewer pixels than the camera delivers. A $1920\times1080$ frame resized
to a 480-pixel canvas keeps one pixel in sixteen, and an object of $12\times12$ sensor pixels reaches the network as
a $3\times3$ blob. This matters wherever many small objects have to be found at once: on a pharmacy counting tray, every
missed tablet makes the count wrong. The usual remedies are a larger input, an extra high-resolution head, or slicing
the frame into tiles \cite{akyon2022sahi}. All of them buy accuracy with compute.

Non-uniform resampling takes another route. The canvas, the image that the detector receives, keeps its size, and
its pixels are redistributed: regions with small objects are magnified and background is compressed
\cite{recasens2018zoom,thavamani2021fovea,thavamani2023lzu,bejnordi2022salisa,zoomdet2026}. The usual evidence is a
comparison at the same canvas size, with the compute of the module that decides where to zoom reported separately or
not at all. Whether the method beats a uniform input enlarged by the same amount of compute is rarely reported. For
sliced inference, much of the gain vanishes under this comparison \cite{becker2026sliced}.

\begin{figure}[t]
\centering
\includegraphics[width=\linewidth]{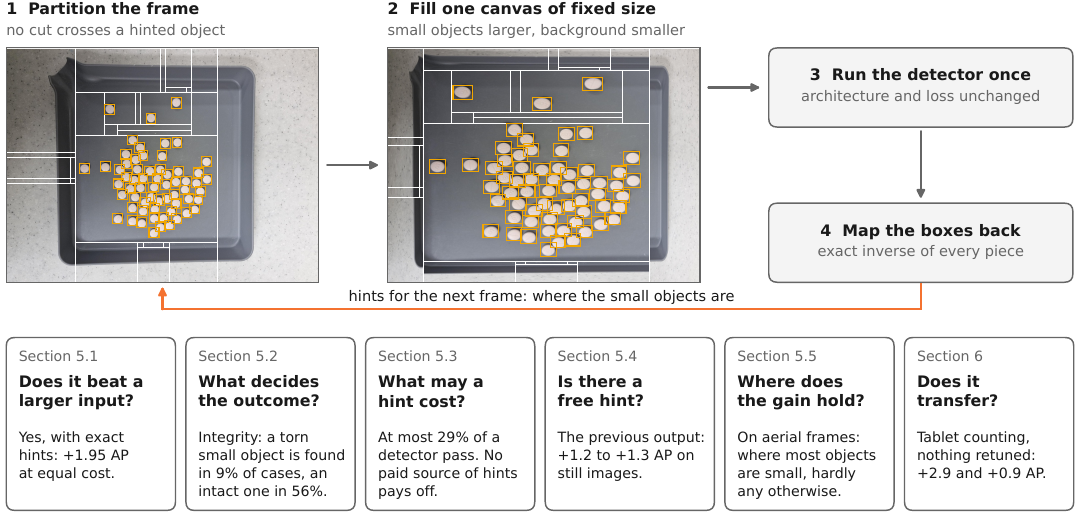}
\caption{The paper at a glance. Top: the method on a photograph of a pharmacy counting tray. White lines are the cuts,
the hinted tablets are outlined; they arrive 1.4 times larger than in a uniform canvas of the same size. In deployment
the detections of one frame are the hints for the next. Bottom: the questions of the experiments, where they are
answered, and the answers; \S\ref{sec:ceiling} to \S\ref{sec:scope} use aerial frames, \S\ref{sec:pharma} uses tablets.
Photograph: Pill Counting \cite{pillcounting}, CC BY 4.0.}
\label{fig:overview}
\end{figure}

We ask the same question of resampling. One unchanged detector is fed by six kinds of non-uniform input, and each is
scored against uniform resizing of the same total cost. Most of what we tried lost, either because knowing where to
zoom cost too much or because the map tore objects apart. This led to a sampler that cannot tear the objects it is
told about.
Fig.~\ref{fig:overview} shows how it works on a pharmacy tray and which questions the experiments answer. Our
contributions are:
\begin{enumerate}
\item \emph{A protocol.} Every method is reported as its gain over uniform resizing at the same total cost, including
the cost of the hints that tell it where to zoom (\S\ref{sec:protocol}).
\item \emph{An integrity law.} In 775\,180 object-level outcomes a torn object, however magnified, is found less often
than an intact one that is not magnified at all. One tear costs a small object as much as a four- to sixfold
magnification gives (\S\ref{sec:integrity}).
\item \emph{Cut-free piecewise resampling.} The whole frame is partitioned by cuts that never cross a hinted object
and fits one canvas for one detector pass (\S\ref{sec:method}). With exact hints it is worth about 1.3 times the
pixels of a uniform input on aerial frames (\S\ref{sec:ceiling}) and, without retuning, 1.2 to 1.3 times on tablet
counting (\S\ref{sec:pharma}).
\item \emph{A bound on the cost of hints, and a hint that is free.} Even perfect hints may cost at most 29\% of the
detector pass they serve; the detector's previous output is free (\S\ref{sec:breakeven}, \S\ref{sec:motion}), and on
tablets it is as good a hint as the annotation (\S\ref{sec:pharma}).
\end{enumerate}

Two limits should be known from the start. On aerial frames the gain depends on the share of small objects: on still
images it grows with this share from $+0.4$ to $+2.7$ AP, and on a video set where they are a minority we found none
(\S\ref{sec:scope}). And the cut-free rule was introduced after the variant planned first had failed on the same
validation images; a second domain, where nothing was changed, is its independent test (\S\ref{sec:pharma}).

%% file: sec/related.tex
\section{Related work}
\label{sec:related}

\paragraph{Resolution.} Small objects profit most from more pixels or finer features \cite{cheng2023sodsurvey}:
feature pyramids \cite{lin2017fpn}, multi-scale processing \cite{singh2018sniper,najibi2019autofocus}, or simply a
larger input \cite{tan2019efficientnet}. The uniformly enlarged input is therefore the natural reference for any
method that claims efficiency. Adaptive methods choose one scale per image \cite{chin2019adascale,zhu2021drnet}; we
redistribute resolution inside the frame.

\paragraph{Slicing and region selection.} SAHI \cite{akyon2022sahi} detects on tiles \cite{unel2019tiling}. Later
work first selects the regions that deserve high resolution, by clustering \cite{yang2019clusdet,liu2024yolc},
density maps \cite{li2020dmnet,meethal2023czdet}, cropping \cite{deng2021glsan,koyun2022focus} or reinforcement
learning \cite{gao2018dynamiczoom,uzkent2020efficient,xu2022adazoom}, or spends compute sparsely on features
\cite{yang2022querydet,du2023ceasc,liu2025esod}. The cost grows with the number of regions and includes the selector.
Much of the gain attributed to slicing has been traced to resolution \cite{becker2026sliced}.

\paragraph{Warps.} Learning to Zoom \cite{recasens2018zoom} magnifies salient regions by differentiable resampling
\cite{jaderberg2015stn}. Separable magnification came to detection with FOVEA \cite{thavamani2021fovea}; LZU
\cite{thavamani2023lzu} inverts the warp on features and reports accuracy against latency over several input scales,
the closest precedent for our comparison; SALISA \cite{bejnordi2022salisa}, a perspective prior
\cite{ghosh2023twoplane} and learned adaptive zoom \cite{zoomdet2026} serve video, driving and UAV imagery. Related
ideas exist in segmentation \cite{marin2019efficient,jin2022learning}, tracking \cite{kou2023zoomtrack} and learned
resizing \cite{talebi2021resize}. These maps are continuous, so an object on a steep gradient is sheared or stretched.
We measure this effect per object and show that it decides the result at equal cost.

\paragraph{Packing and temporal hints.} Pack and Detect \cite{kumar2018pack}, UFPMP-Det \cite{huang2022ufpmp}, Remix
\cite{jiang2021remix} and Mondrian \cite{mondrian2024} cut the frame into regions and pack or schedule them. Our
sampler belongs to this line and differs in three ways: it keeps the whole frame, so objects without a hint are still
seen; it needs one canvas and one pass; and its cuts may not cross a hinted object. Previous frames guide the current
one in much of video recognition \cite{zhu2017dff,chin2019adascale,thavamani2021fovea,bejnordi2022salisa}, and motion
features have selected tiles \cite{flyrouter2026}. We add a bound on what a hint may cost and a way to keep a hard
constraint under motion. Piecewise scaling with protected regions is known from image retargeting
\cite{avidan2007seam,wang2008scalestretch,rubinstein2010retarget}.

%% file: sec/protocol.tex
\section{Evaluation at equal cost}
\label{sec:protocol}

\paragraph{Cost and frontier.} The compute of a convolutional detector is proportional to the number of its input
pixels. We therefore define the cost $c$ of a run as its canvas area relative to a canvas with a long side of 640
pixels: 0.56 for 480, 1 for 640 and 2.25 for 960. A network that produces the hints is charged in the same units.
Training the detector with uniform resizing at several canvas sizes gives the \emph{uniform frontier}
\begin{equation}
  \AP_{\mathrm{uni}}(c) = a + b \ln c .
  \label{eq:frontier}
\end{equation}
For YOLO26n on VisDrone, runs at 480, 640 and 960 pixels (13.94, 18.08 and 23.92 AP) give $a = 18.08$ and
$b = 7.20$.

\paragraph{Gain.} A method with accuracy $\AP$ at total cost $c$ is scored by
\begin{equation}
  D = \AP - \AP_{\mathrm{uni}}(c), \qquad \rho = \exp(D / b).
  \label{eq:gain}
\end{equation}
$D \le 0$ means that a larger uniform input is at least as good as the method; $\rho$ is the factor by which the
uniform input would have to grow in pixels to match it. At the 480 and 640 canvases $D$ is simply the difference to a
uniform model trained at the same canvas. The fitted line enters only in $\rho$ and where a hint has a cost.

\paragraph{How well the frontier is known.} Three points and two coefficients leave almost no residual here, which is
a coincidence and not a measure of accuracy. A fit to all seven uniform runs that we have, repeated seeds included,
gives $a = 18.02$ and $b = 7.14$; the means of the three canvas sizes lie up to 0.11 AP off this line. Resampling every run with a
standard deviation of 0.15 AP, the largest we observed, puts the slope between 6.90 and 7.38, and no $D$ changes sign
(Appendix~\ref{app:protocol}). Three sizes cannot show whether the frontier bends, so we use it only between 480 and
960 pixels.

\paragraph{Set-up.} The detector is YOLO26n \cite{yolo26}, unchanged in architecture and loss. VisDrone-DET
\cite{zhu2022visdrone} has 6471 training and 548 validation images in ten classes; 69\% of the 38\,759 validation
objects are smaller than $32^2$ pixels. One base model is trained for 100 epochs at 640 pixels from COCO weights.
Every variant, the uniform controls included, is a 30-epoch fine-tune of it on canvases made by its own sampler.
Predictions are mapped back to the native frame and scored with the COCO protocol \cite{lin2014coco}; the size classes
of APs, APm and APl refer to native pixels. Repeated runs are paired by seed.

\paragraph{Registered criteria.} The study was run in stages. For each stage the conditions and the decision criterion
were written down before its first accuracy number, and we report the stages that failed. Findings that were not
planned are marked post hoc (\posthoc). The cut-free rule is one of them: it was introduced after a softer variant had
failed on the validation set. Section~\ref{sec:pharma} tests it on data that played no part in that decision.

%% file: sec/method.tex
\section{Cut-free piecewise resampling}
\label{sec:method}

\paragraph{The map.} A frame of $W\times H$ pixels has to fill a canvas of $w\times h$ pixels; $u = w/W$ is the uniform
scale. The sampler receives a list of \emph{hint boxes}, the places where objects are expected: ground truth in the
ceiling experiments, detections of the previous frame in deployment. A k-d tree \cite{bentley1975kd} cuts the frame
into rectangular \emph{pieces} $R_i$, and the same sequence of cuts, in other proportions, divides the canvas into
rectangles $Q_i$. Every piece is resized onto its own rectangle (Fig.~\ref{fig:overview}, top):
\begin{equation}
  T(p) = q_i + \mathrm{diag}(s^x_i, s^y_i)\,(p - r_i), \qquad p \in R_i,
  \label{eq:map}
\end{equation}
where $r_i$ and $q_i$ are the top left corners of $R_i$ and $Q_i$, and $s^x_i, s^y_i$ are the two scales of the piece.
The map is affine inside a piece and jumps at the seams between pieces, which is why a seam must not cross an object.
It is a two-dimensional relative of the generalised L\"uroth map \cite{luroth1883}. Two decisions define the tree.

\paragraph{How much canvas a region gets.} Hints smaller than $32^2$ pixels are \emph{small}; they attract resolution.
On each axis of a tree node we project the small hints, extended by half their size on every side, and smooth the
result to a saliency $s(x) \in [0,1]$. Larger hints enter with a weight of 0.3, so that large objects are not
compressed like background. The canvas length $\ell$ of the node is then distributed with the density
\begin{equation}
  g(x) = \mathrm{clip}\bigl(\kappa\,(0.1 + s(x)),\; u/2,\; 1\bigr), \qquad \sum_{x} g(x) = \ell ,
  \label{eq:density}
\end{equation}
where $\kappa$ makes the sum fit. Nothing is shown above native resolution or below half the uniform scale.

\paragraph{Where a cut may go.} A piece has a constant scale, so a cut replaces $g$ by its mean on each side. We take
the axis and the position that lose least by this, as in a regression tree. \emph{A position strictly inside the
projection of a hint box, small or large, is not a candidate.} The two children share the canvas in proportion to the
sum of $g$. A node stays whole at depth 12, when it contains no small hint, or when no admissible cut helps. The
algorithm and all parameters are in Appendix~\ref{app:impl}. They were fixed on training images and are the same in
every experiment of the paper.

\paragraph{What is guaranteed.} By construction, (i)~the canvas has exactly the budgeted number of pixels, without
padding or overlap; (ii)~every hinted object lies in one piece and is transformed by one affine map; (iii)~all scales
lie between $u/2$ and 1, so an object without a hint is still seen at no less than half the uniform scale;
(iv)~without small hints the sampler is uniform resizing.

\paragraph{What is not guaranteed: shape.} The two scales of a piece differ, for pieces with small objects by a median factor of
1.26 (90th percentile 1.91). A round object therefore reaches the detector as an ellipse (Fig.~\ref{fig:pharma}). The
detector is trained on such canvases and boxes are mapped back exactly, but classes that differ only in shape could
suffer; we return to this in \S\ref{sec:limits}.

\paragraph{Hints from the previous frame.} In deployment the hints are the detections of the previous frame with a
confidence of at least 0.1. Objects move and boxes are imprecise, so every hint box is dilated by $\gamma$ pixels when
admissible cuts are chosen. The magnification is not affected.

\paragraph{In numbers.} With exact hints and a 480 canvas, a VisDrone frame is cut into a median of 64 pieces. Small
objects become 1.53 times larger than on a uniform canvas (median), the other objects 1.15 times; about a quarter of
the frame is magnified, and the rest, mostly background, is compressed.

%% file: sec/exp_ceiling.tex
\subsection{Does it beat a larger input?}
\label{sec:ceiling}

We first give every sampler exact hints, the ground-truth boxes, for free. This is the upper bound of what a map can
do. Four maps are compared with uniform resizing. The \emph{separable magnifier} has one density per axis for the
whole frame \cite{thavamani2021fovea}; it tears no object but magnifies whole rows and columns. The \emph{stitched
warp grid} is a continuous map joined from bands; it magnifies most, at the price of shear. \emph{Pieces with soft
cuts} are our partition with a penalty for every crossed box in place of the prohibition. \emph{Cut-free pieces} are
the method of \S\ref{sec:method}.

\begin{table}[t]
\centering\small
\caption{Samplers with exact hints on VisDrone-DET val, YOLO26n, seed 0. $D$ is the gain over the uniform model at
the same canvas. \posthoc\ Designed after the validation result of the soft-cut variant was known.}
\label{tab:ceiling}
\begin{tabular}{llrrrrrr}
\toprule
canvas & sampler & AP & AP75 & APs & APm & APl & $D$ \\
\midrule
\multirow{5}{*}{480} & uniform & 13.94 & 12.91 & 6.77 & 21.31 & 37.53 & 0 \\
 & stitched warp grid & 9.28 & 5.40 & 8.91 & 9.53 & 22.82 & $-4.66$ \\
 & pieces, soft cuts & 13.98 & 12.64 & 10.94 & 16.58 & 28.75 & $+0.04$ \\
 & separable magnifier & 15.34 & 13.57 & 10.77 & 19.24 & 32.54 & $+1.40$ \\
 & pieces, cut-free\posthoc & \textbf{15.78} & \textbf{14.63} & 10.48 & 20.30 & \textbf{38.91} & $\mathbf{+1.84}$ \\
\midrule
\multirow{5}{*}{640} & uniform & 18.08 & 17.36 & 10.27 & 26.41 & 40.13 & 0 \\
 & stitched warp grid & 12.74 & 8.97 & 11.48 & 14.37 & 28.69 & $-5.34$ \\
 & pieces, soft cuts & 18.89 & 17.67 & 15.05 & 22.41 & 35.56 & $+0.81$ \\
 & separable magnifier & 19.56 & 18.83 & 14.32 & 24.01 & 39.90 & $+1.48$ \\
 & pieces, cut-free\posthoc & \textbf{20.01} & \textbf{19.16} & 13.98 & 26.06 & 38.70 & $\mathbf{+1.93}$ \\
\midrule
960 & uniform & 23.92 & 23.84 & 16.27 & 33.21 & 45.03 & 0 \\
\bottomrule
\end{tabular}
\end{table}

\begin{figure}[t]
\centering
\includegraphics[width=\linewidth]{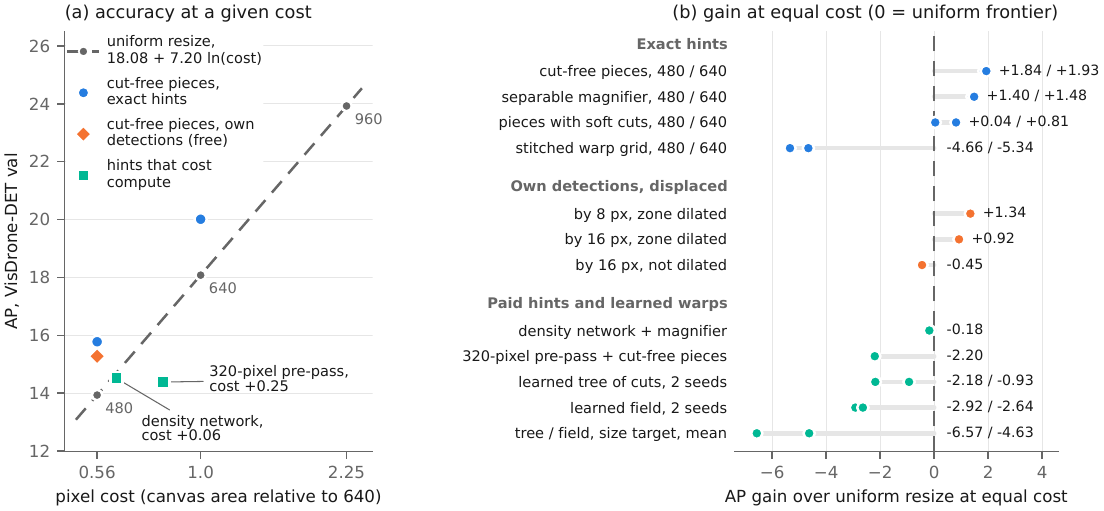}
\caption{All methods at equal cost on VisDrone-DET val. (a) Accuracy against pixel cost; dashed: the uniform frontier.
(b) Gain over the frontier. A clear gain needs a map that keeps objects whole and hints that cost nothing. Own
detections and paid hints are the subject of \S\ref{sec:motion} and \S\ref{sec:breakeven}. Learned warps are compared
with their own uniform control.}
\label{fig:frontier}
\end{figure}

The cut-free partition gains $+1.84$ AP at 480 and $+1.93$ at 640 (Table~\ref{tab:ceiling}), as much as 1.3 times the
pixels would give a uniform input, with $+3.7$ APs at both sizes. Fig.~\ref{fig:frontier} places it among all methods of
the paper. The other maps show why it works:
\begin{itemize}
\item Soft cuts win more on small objects ($+4.2$ APs at 480) but nothing in total ($+0.04$ AP), because larger
objects are torn: APm falls from 21.3 to 16.6.
\item The stitched grid loses 4.7 to 5.3 AP. It still finds the objects (its AP50 is within 2.8 points of uniform) but
cannot localise them.
\item The magnifier tears nothing and gains $+1.40$ and $+1.48$. The partition adds about 0.45 AP to that.
\end{itemize}

\paragraph{Repeatability.} With three paired seeds at 480 the partition gains $+1.84$, $+2.00$ and $+2.02$ AP (mean
$+1.95$) and the magnifier $+1.40$, $+1.26$ and $+1.45$ (mean $+1.37$); the partition is ahead in every seed. At 640
the cut-free model has one seed. Two more uniform runs at 640 scored lower than the one in the table, so $+1.93$ is
the conservative figure (Appendix~\ref{app:protocol}).

\paragraph{Registered criterion.} We had asked for a gain of at least $+1.0$ AP. The soft-cut partition, the variant
planned in advance, missed it. The cut-free rule came later and meets it in every seed.

\takeaway{With exact hints the cut-free partition is worth 1.3 times the pixels of a uniform input. Maps that magnify
more but tear or shear objects gain less or nothing.}

%% file: sec/exp_integrity.tex
\subsection{What decides the outcome?}
\label{sec:integrity}

The comparison above suggests that keeping an object whole matters more than magnifying it. We tested this on single
objects. One trained model, the cut-free 480 model, sees 20 variants of the same validation frames that differ only in
the hints given to the sampler: exact, incomplete, displaced or predicted. For each of the 775\,180 object-variant
pairs we record the magnification relative to a uniform canvas, whether the object was found (right class, IoU at
least 0.5, confidence at least 0.05), and whether it was \emph{torn}: the largest and the smallest magnification
inside its box differ by more than a factor of two. In this sense seams and steep warps tear objects alike.

\begin{figure}[t]
\centering
\includegraphics[width=\linewidth]{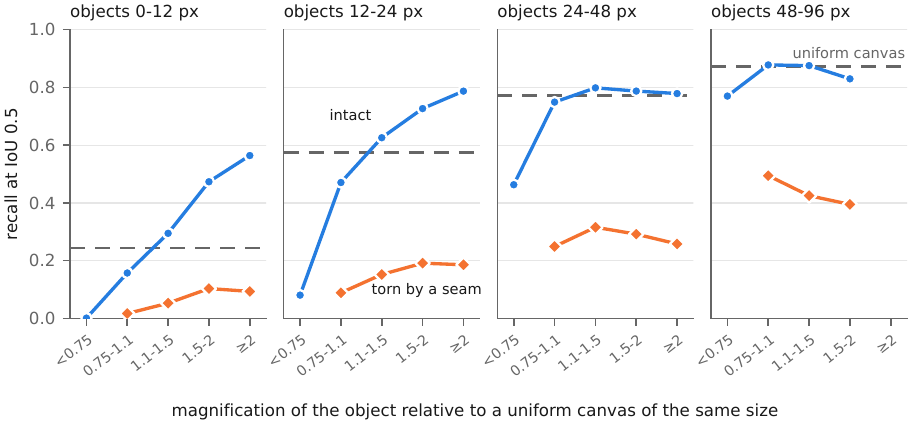}
\caption{Recall of one fixed detector on 775\,180 object-variant pairs, by object size (at a 960-pixel long side) and
by magnification relative to a uniform canvas. Torn objects (orange) are mostly missed at any magnification;
magnification helps intact objects (blue) only below about 24 px. Dashed: the uniform detector at the same canvas
size. Bins with fewer than 300 objects are omitted.}
\label{fig:integrity}
\end{figure}

Fig.~\ref{fig:integrity} shows three facts, which we call the integrity law.

\emph{Tearing dominates.} Among objects of up to 12 px that are magnified at least twice, 56.4\% of the intact ones are
found and 9.4\% of the torn ones. An intact object of this size without magnification is found in 15.7\% of cases. In
every size class a torn object, however magnified, is found less often than an intact one that is not magnified.

\emph{Magnification helps only small objects.} Below 24 px recall grows with magnification. Above 24 px it is
nearly flat and falls clearly only when the object is compressed.

\emph{A tear costs as much as a four- to sixfold magnification gives.} This exchange rate comes from a logistic model of
recall on size, magnification and tearing for objects under 24 px. On all 20 variants the rate is 4.2, with a 95\%
interval of 4.0 to 4.3 from a bootstrap over images. It also depends on the mix of variants: on a subset of five, four
different models give 5.9 to 6.3, with intervals from 5.3 to 7.1 (Appendix~\ref{app:objects}). We therefore quote a
range and not a constant.

Torn objects are not merely unfamiliar to the detector: a model trained on canvases that contain them is as sensitive to
tearing as one trained without them (Table~\ref{tab:boot}).

\takeaway{A sampler should be judged first by how many objects it tears and only then by how much it magnifies.}

%% file: sec/exp_allocators.tex
\subsection{What may a hint cost?}
\label{sec:breakeven}

A real source of hints is incomplete and may need compute of its own. Let $G(r)$ be the gain of the sampler on a canvas
of cost $c_0$ when free hints cover a share $r$ of the small objects. A source of cost $c_a$ raises the total cost to
$c_0 + c_a$, and at that cost uniform resizing is better by $b \ln(1 + c_a/c_0)$. The source pays off only if
\begin{equation}
  c_a < c_0 \left( e^{G(r)/b} - 1 \right).
  \label{eq:breakeven}
\end{equation}
We measured $G(r)$ by hiding a part of the exact hints (Fig.~\ref{fig:hints}a). On a 480 canvas a perfect source may
cost at most 29\% of the detector pass that it serves (28 to 31\% given the uncertainty of the frontier). At a recall
of one half the bound is 4\%. At one quarter no price is low enough: objects without a hint are compressed, and their
loss outweighs the gain of the others.

\begin{table}[t]
\centering\small
\caption{Sources of hints for the cut-free 480 model on VisDrone-DET val, without retraining. Cost: compute of the
source in units of a 640-pixel detector pass (the 480 canvas itself costs 0.56). Recall: share of small objects with a
hint. Area: share of the frame marked as small objects. $D$ is taken at the total cost.}
\label{tab:allocators}
\begin{tabular}{lrrrrr}
\toprule
source of hints & cost & recall & area & AP & $D$ \\
\midrule
exact boxes (ceiling) & 0 & 1.00 & 0.12 & 15.78 & $+1.84$ \\
own detections on the same frame & 0 & 0.64 & 0.05 & 14.75 & $+0.81$ \\
\midrule
320-pixel pre-pass of the detector & 0.250 & 0.54 & 0.05 & 14.26 & $-2.33$ \\
small density network on a thumbnail & 0.063 & 0.90 & 0.19 & 12.28 & $-2.42$ \\
\quad same, large objects protected\posthoc & 0.063 & 0.90 & 0.19 & 13.97 & $-0.73$ \\
\quad same, if its density map were perfect & 0.063 & 1.00 & 0.12 & 14.97 & $+0.27$ \\
\bottomrule
\end{tabular}
\end{table}

\paragraph{Real sources.} Table~\ref{tab:allocators} compares them. A 320-pixel pre-pass of the same detector costs
more than the bound allows at any recall. A small density network on a thumbnail is cheap and covers 90\% of the small
objects, but it marks 19\% of the frame where exact hints mark 12\%, and it ignores the borders of objects. A hint must
be tight as well as complete. The best paid set-up we found, this network with a magnifier after fine-tuning, reaches
$D = -0.18$: at the frontier within noise, not above it. The only real source above the frontier is the detector's own
output, which costs nothing.

\paragraph{Learned warps and tiling.} A warp trained inside the detector needs no hints. We tried a tree of cuts and a
free displacement field in the manner of \cite{zoomdet2026}. None of 15 runs reached its own uniform control, and at
equal cost $D$ ranges from $-0.93$ to $-8.10$ (Appendix~\ref{app:warps}). These warps find more tiny objects and lose
the localisation of larger ones. This is a result about our training regime, a 30-epoch fine-tune, and not a
reproduction of the published method. Tiling, a 640-pixel pass followed by up to twelve enlarged crops, was tested in
twelve configurations. They lie between 5.7 AP below and 0.4 AP above the uniform curve of the same checkpoint
(Appendix~\ref{app:tiles}).

\takeaway{A source of hints has to be nearly free and tight. No paid source that we measured pays off, and neither does
a warp learned inside the detector.}

%% file: sec/exp_motion.tex
\subsection{Is there a free hint?}
\label{sec:motion}

In a video there is one: the detections of the previous frame. They are incomplete and imprecise, and the objects have
moved since. We study this on still images. The hints are the detector's own detections on the same image, each
displaced by $d$ pixels in a random direction. Independent displacement is the hard case, because the common motion of
the camera can be removed by registering the frames. No model is retrained.

\begin{figure}[t]
\centering
\includegraphics[width=\linewidth]{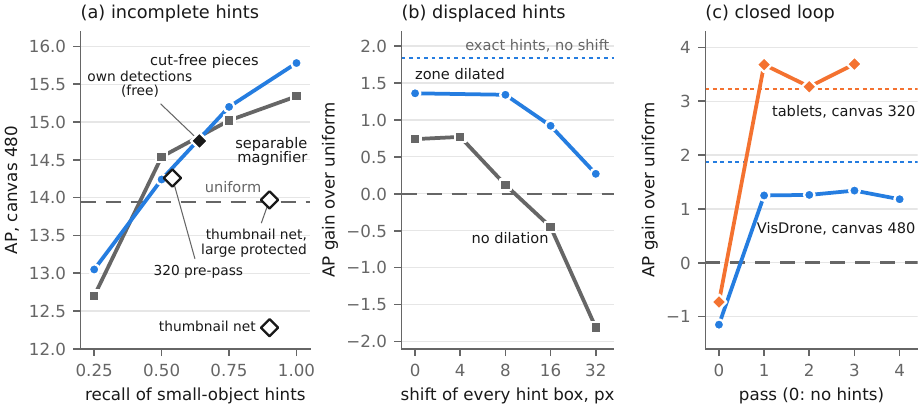}
\caption{What a hint must be. (a) Accuracy at a 480 canvas against the recall of exact hints; dashed: uniform resizing.
Diamonds: real sources (filled: free; open: paid, the cost is not shown on this axis). (b) Gain when the hints are own
detections displaced by $d$ px, without dilation and with the zone around each hint dilated by $\max(d, 8)$ px;
dotted: exact hints. (c) Closed loop: every pass takes the detections of the previous pass as hints; dotted lines of
the same colour: ceilings with exact hints.}
\label{fig:hints}
\end{figure}

\paragraph{Displacement.} Without dilation the gain falls from $+0.74$ to $+0.12$ AP at 8 px and to $-0.45$ at 16 px,
because cuts begin to cross real objects. Dilating the protected zone by the expected displacement brings it back:
$+1.34$ at 8 px and $+0.92$ at 16 px, against a registered criterion of $+0.37$ at 16 px (Fig.~\ref{fig:hints}b). At
32 px only $+0.27$ is left. The other two seeds give $+1.45$ and $+1.59$ at 8 px. Dilation helps even without
displacement (from $+0.74$ to $+1.36$), because it absorbs the localisation errors of the hints.

\paragraph{Closed loop.} In deployment the hints come from a pass that itself used hints. We imitate a static scene:
pass 0 sees the uniform canvas, and every later pass takes the detections of the pass before it. The loop is stable. It
gains $+1.2$ to $+1.3$ AP in each of four passes, about two thirds of the ceiling (Fig.~\ref{fig:hints}c). It does not
climb further, because the hints cover only about half of the small objects. More hints do not help: a lower confidence
threshold adds false ones, which dilute the magnification of the true ones. A frame without hints costs 1.15 AP against
the uniform model; this concerns only the first frame of a sequence, where the uniform weights could be used instead.

\paragraph{Training.} A model trained on incomplete and shifted hints is not better in this role than the one trained on
exact hints (15.52 AP against 15.28 to 15.53; the registered criterion is not met), so the latter is the model to deploy
(Appendix~\ref{app:hints}).

\takeaway{With a zone dilated by the expected motion, the detector's previous output is a usable free hint. On still
images it keeps two thirds of the ceiling and tolerates motion of about 16 px.}

%% file: sec/exp_scope.tex
\subsection{Where does the gain hold?}
\label{sec:scope}

\paragraph{Share of small objects\posthoc.} We sorted the validation images by the share of small objects in them, cut
the list into three equal groups and scored the three paired seeds of \S\ref{sec:ceiling} on each group. The gain grows
with the share in every seed, from $+0.43$ AP to $+2.68$ on average (Table~\ref{tab:sizemix}). Small objects gain about
the same everywhere. What changes is the price paid by medium objects, which is 2.0 APm in the first group and nothing
in the third. The mean of $+1.95$ AP is therefore a property of the mix of this benchmark as much as of the method.

\begin{table}[t]
\centering\small
\caption{Gain of the cut-free canvas at 480 by the share of small objects in the image\posthoc. Exact hints, three
paired seeds; APs and APm: mean change against uniform resizing.}
\label{tab:sizemix}
\setlength{\tabcolsep}{4pt}
\begin{tabular}{lrrrrlrr}
\toprule
group of images & small objects & images & uniform AP & mean $D$ & $D$ per seed & APs & APm \\
\midrule
fewest small & 43\% & 182 & 19.24 & $+0.43$ & $+0.02$, $+0.67$, $+0.60$ & $+3.99$ & $-2.00$ \\
middle & 67\% & 183 & 13.82 & $+2.03$ & $+2.02$, $+2.03$, $+2.05$ & $+3.98$ & $-0.57$ \\
most small & 85\% & 183 & 11.84 & $+2.68$ & $+2.54$, $+2.77$, $+2.73$ & $+3.62$ & $-0.05$ \\
\midrule
all & 69\% & 548 & 13.97 & $+1.95$ & $+1.84$, $+2.00$, $+2.02$ & $+3.79$ & $-0.99$ \\
\bottomrule
\end{tabular}
\end{table}

\paragraph{Annotated video.} On the validation part of VisDrone-VID (seven sequences, 2846 frames), with models trained
on still images only, the closed loop does not transfer. At the registered dilation of 8 px it is 0.97 AP below uniform
resizing (14.09 against 15.06), and even exact hints only equal it (15.00). Small objects are a minority here: 78\% of
the objects lie in frames like those of the first group above. The one sequence dominated by small objects gains $+2.6$
AP with exact hints and $+1.4$ in the loop. The test has limits. It rests on one pair of models. Even without hints
the difference between the two ranges from $-10.0$ to $+3.1$ AP over the sequences (Appendix~\ref{app:video}).

\paragraph{Hardware.} Our cost is counted in pixels, and the result matters only where pixels cost time. On a desktop
GPU they hardly do: a nano detector needs 1.45 ms at $384\times640$ and 1.67 ms at $736\times1280$, so the right choice
there is the largest uniform input. Pixels are the limit on embedded devices, with larger detectors or with many
streams, but we did not measure embedded latency. Our fast implementation produces the canvas and maps the boxes back in
about 6 ms per frame on a desktop CPU without loss of accuracy. Building the partition takes 26 to 43 ms in Python
(Appendix~\ref{app:impl}).

\takeaway{On aerial frames the gain comes at the expense of some medium objects. It pays where small objects are the
majority and pixels are expensive, and is close to neutral elsewhere.}

%% file: sec/exp_pharma.tex
\section{Does it transfer? Tablet counting}
\label{sec:pharma}

The cut-free rule was chosen on VisDrone validation results. To test it on data that played no part in that choice, and
outside aerial imagery, we repeated the main experiments on photographs of pharmacy trays. No parameter of the sampler
was changed.

\paragraph{Data.} Pill Counting \cite{pillcounting} has 1469 training and 182 validation photographs of tablets and
capsules, annotated as one class, with a median of 50 objects per image. Earlier work on pills identifies single units
\cite{usuyama2020epillid}; here all of them have to be found. Frames are reduced to a long side of 960 pixels, and the
canvases are 320 and 480. Only 79 of the 182 validation frames contain an object below the 32-pixel threshold of the
sampler; on the others it is uniform resizing.

\begin{table}[t]
\centering\small
\caption{Tablet counting with exact hints. AP columns: seed 0. $D$: gain over uniform resizing at the same canvas, for
seeds 0, 1, 2 and their mean. Shrunk: share of the larger tablets that come out more than 5\% smaller than on the
uniform canvas, in the 79 frames where the sampler acts.}
\label{tab:pharma}
\setlength{\tabcolsep}{4pt}
\begin{tabular}{llrrrlrr}
\toprule
canvas & sampler & AP & APs & APm & $D$ per seed & mean $D$ & shrunk \\
\midrule
\multirow{3}{*}{320} & uniform & 80.59 & 74.07 & 82.60 & & 0 & \\
 & separable magnifier & 79.80 & 84.25 & 78.22 & $-0.79$ & & 46\% \\
 & pieces, cut-free & \textbf{83.82} & 83.88 & \textbf{83.78} & $+3.23$, $+2.94$, $+2.47$ & $\mathbf{+2.88}$ & 7\% \\
\midrule
\multirow{3}{*}{480} & uniform & 88.83 & 85.05 & 89.99 & & 0 & \\
 & separable magnifier & 88.69 & 88.69 & 88.61 & $-0.14$ & & 39\% \\
 & pieces, cut-free & \textbf{89.69} & 87.97 & \textbf{90.21} & $+0.86$, $+0.73$, $+1.09$ & $\mathbf{+0.89}$ & 1\% \\
\midrule
640 & uniform & 91.73 & 88.33 & 92.84 & & 0 & \\
\bottomrule
\end{tabular}
\end{table}

\paragraph{Result.} The partition gains $+2.88$ AP at 320 and $+0.89$ at 480, with the same sign in all three seeds
(Table~\ref{tab:pharma}). This is worth 1.33 and 1.19 times the pixels of the uniform input, close to the 1.3 of
VisDrone. Our first registered criterion, at least $+1$ AP at both canvases, is met at 320 and missed at 480. The
criterion registered for the repetition, at least $+1$ at 320 and above zero at 480 in the worst seed, is met.

\paragraph{Who pays for the magnification\posthoc.} Small tablets are only 26\% of the objects, so the majority rule of
\S\ref{sec:scope} does not carry over. A tray offers enough empty background: the partition shrinks 7\% of the larger
tablets at 320 and 1\% at 480, against 19\% of the larger objects on VisDrone, and it gains even in the frames where
small tablets are few (Appendix~\ref{app:pharma}). The separable magnifier enlarges whole rows and columns. It shrinks
46\% and 39\% of the larger tablets and falls below uniform resizing.

\begin{figure}[t]
\centering
\includegraphics[width=0.86\linewidth]{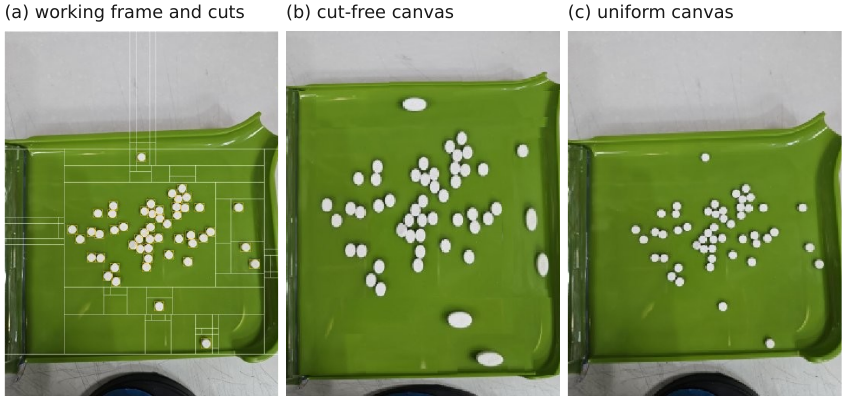}
\caption{A validation photograph of the second domain. (a) Working frame with the cuts; none crosses a tablet. (b) The
cut-free canvas. (c) The uniform canvas of the same size. Isolated tablets are stretched along one axis: the map keeps
objects whole but does not keep their shape.}
\label{fig:pharma}
\end{figure}

\paragraph{Free hints.} In the closed loop of \S\ref{sec:motion} the worst of three passes gains $+3.27$ AP at 320 and
$+0.78$ at 480, level with exact hints. The hints are better than on VisDrone: after the first, uniform pass they cover
96\% of the small tablets at 320, against 40\% of the small objects there. The loop runs on still images;
Appendix~\ref{app:pharma} adds an unannotated clip.

\takeaway{With nothing retuned, the sampler gains $+2.9$ AP at the tight budget and $+0.9$ at the looser one, and the
detector's own output is as good a hint as the annotation.}

%% file: sec/discussion.tex
\section{Discussion}
\label{sec:discussion}

\paragraph{Three conditions.} In our experiments non-uniform resampling beat a larger uniform input by 1 AP or more only
when three conditions held together. \emph{Geometry:} empty background pays for the magnification, or the objects that
pay are few. On VisDrone the partition shrinks one in five of the larger objects and needs a majority of small ones; on
the trays it shrinks hardly any and needs no majority. \emph{Integrity:} the map tears no object; a hard constraint
achieves this, a penalty does not. \emph{A free and tight hint:} its source costs next to nothing and marks the objects,
not the area around them. What fell short fails at least one of them: the stitched grid and the soft cuts on integrity,
learned warps on integrity and cost, pre-passes and tiling on cost. The magnifier on the trays and our own sampler on
the video set fail on geometry.

\paragraph{Why integrity.} A detector tolerates a change of scale: above 24 px its recall is nearly flat over a twofold
range of magnification. It does not tolerate an object whose parts arrive at different scales. Small objects gain from
magnification but are a few pixels wide and seldom hit by a cut. The objects that cuts do hit are medium and large, and
these have nothing to gain. A sampler tuned for magnification thus pays for many small gains with fewer large losses.

\paragraph{A recipe.} For a new camera and task we suggest four steps. (1)~Measure the uniform frontier at two or three
canvas sizes, with repeated seeds at one of them. If the hardware can afford a larger input, use it. (2)~Build the
partitions from the annotations and count the larger objects that shrink. If many do and small objects are a minority,
stop. (3)~Train the cut-free model with exact hints and compare it with the uniform model at the same canvas. (4)~Run the closed loop with a dilation equal to the expected
motion between frames. Steps 2 and 4 need no training.

\paragraph{Published gains.} The equal-cost view changes the unit of published gains and not necessarily their sign.
With our slope, a reported $+1.3$ AP at $+10.3\%$ compute \cite{zoomdet2026} corresponds to about $+0.6$ AP at equal
cost. The slope of another detector may differ, so this is only an indication. We encourage reporting the uniform
frontier next to any method that allocates resolution.

%% file: sec/closing.tex
\section{Limitations}
\label{sec:limits}

\paragraph{Shape is not preserved.} The sampler keeps objects whole but not their aspect ratio: a round object arrives
as an ellipse, and a different one in every piece. We did not measure what this costs. On VisDrone the cost is already
inside the reported AP but cannot be separated from it, and the second domain has a single class. A task with round and
oval tablets as two classes is a harder case, because the sampler turns one shape into the other, and it could lose
what the magnification gains. A bound on the ratio of the two scales would limit the effect; it is untested.

\paragraph{Derived estimates are uncertain.} The frontier rests on three canvas sizes. Its slope is known to about
$\pm 0.25$, but a bend cannot be excluded, so $\rho$, the bound on the cost of hints and the corrected published gain
hold only between 480 and 960 pixels and for this detector and data set. The exchange rate between tearing and
magnification depends on the hint variants in the fit and is an order of magnitude, not a constant. The integrity law
is also observational: objects are torn more often in crowded regions, which are harder for other reasons as well.

\paragraph{No gain on annotated video.} Our explanation, too few small objects, was formulated after the result and
tested on still aerial images only; on the trays the gain needs no majority of small objects. We claim neither a gain on
video in general nor its absence. The tests on still images do not cover objects that enter the scene, scene cuts or
motion blur.

\paragraph{No embedded latency.} Cost is counted in pixels; the partition is not real-time in Python.

\paragraph{One detector, few seeds.} All runs use one nano-sized convolutional detector; larger models and transformers
may behave differently. Repeated seeds exist for the main comparison at 480 and on the second domain. The other rows are
single runs, to be read with the spread of 0.1 to 0.3 AP between repeated runs in mind.

\paragraph{Reuse of validation data.} The cut-free rule was chosen after a look at the 548 images behind all VisDrone
results. The independent check, the second domain, is small.

\section{Conclusion}

At equal cost, non-uniform resampling clearly helped small-object detection only when no object was torn, the hints were
free and tight, and empty background rather than other objects paid for the magnification. Cut-free piecewise resampling
meets the first condition by construction and keeps the whole frame in one canvas for one pass of an unchanged detector.
With exact hints it is worth 1.3 times the pixels of a uniform input on VisDrone and 1.2 to 1.3 times on a second domain
without retuning. With the detector's previous output as a free hint, on still images, it keeps two thirds of this gain
on VisDrone and all of it on tablets. On an aerial video set where small objects are a minority it gave nothing. Open
questions for future work are the gain on a video benchmark that matches the scope of the method, latency on embedded
hardware, and classes that differ only in shape.

\section*{Data and code availability}

VisDrone-DET and VisDrone-VID \cite{zhu2022visdrone} and Pill Counting \cite{pillcounting} are public. The samplers, the
evaluation scripts, the stage protocols with their registered criteria and the results of every run will be released with
the paper.

\section*{Declaration of generative AI use}

During the preparation of this work the authors used Claude Code (Anthropic) to write and run the experiment code, to
analyse the results, to search and check the literature, and to draft and edit the text. The figures were drawn by
scripts written with its help; generative AI was not used to create or alter any photograph or video frame. The authors
reviewed and edited the content and take full responsibility for it.

%% file: sec/appendix.tex
\appendix

\section{Protocol and the uncertainty of the frontier}
\label{app:protocol}

\paragraph{Training and scoring.} We use version 8.4.83 of the Ultralytics library with its default hyperparameters and a
batch of 16. The headline AP of the reference COCO code counts at most 100 detections per class and image. With a cap
of 500 the mean paired gain at 480 is $+1.96$ instead of $+1.95$, and no conclusion changes. The second domain has
images with more than 100 objects of one class and is scored with the cap of 500.

\paragraph{Seeds.} The library seeds its data loader with a constant, so two runs with the same settings are identical.
Our seed also shifts the loader seed, which changes the order of the data and of the augmentations. A variant and its
control with the same seed see the data in the same order. Table~\ref{tab:seeds} lists the repeated runs. The criterion
registered for the repetition, a mean gain of at least $+1.0$ AP with every seed above zero, is met at 480. Scoring the
last checkpoint instead of the best one changes the gain by less than 0.1 AP. At 640 the cut-free model has one
seed; two further uniform runs give 17.92 and 17.79 AP against the 18.08 of Table~\ref{tab:ceiling}.

\begin{table}[htbp]
\centering\small
\caption{Three paired seeds at the 480 canvas on VisDrone-DET val, AP. $D$: gain of the cut-free model with exact hints
over the uniform model. Last column: cut-free model with its own detections displaced by 8 px as hints
($\gamma = 8$).}
\label{tab:seeds}
\begin{tabular}{rrrrrr}
\toprule
seed & uniform & magnifier & cut-free & $D$ & cut-free, own hints \\
\midrule
0 & 13.94 & 15.34 & 15.78 & $+1.84$ & 15.28 \\
1 & 14.02 & 15.28 & 16.02 & $+2.00$ & 15.47 \\
2 & 13.94 & 15.39 & 15.96 & $+2.02$ & 15.53 \\
\midrule
mean & 13.97 & 15.34 & 15.92 & $+1.95$ & 15.43 \\
\bottomrule
\end{tabular}
\end{table}

\paragraph{Uncertainty of the frontier.} The seven uniform runs are the three at 480 in Table~\ref{tab:seeds}, three at
640 (18.08, 17.92, 17.79) and one at 960 (23.92). We refitted Eq.~\eqref{eq:frontier} to all seven and then resampled
them 10\,000 times with a standard deviation of 0.15 AP. This is the spread of the three runs at 640, the largest that
we observed; for the single run at 960 it is an assumption. Table~\ref{tab:frontierunc} shows the effect on the derived
quantities. The paid source closest to the frontier has $D = -0.18$, and the frontier at its cost is known to
$\pm 0.14$ AP. The resampling covers noise only, not the log-linear form itself.

\begin{table}[htbp]
\centering\small
\caption{Quantities derived from the uniform frontier: value in the paper (three runs), value from a fit to all seven
runs, and 95\% interval of the resampling.}
\label{tab:frontierunc}
\begin{tabular}{lrrr}
\toprule
quantity & in the paper & seven runs & 95\% interval \\
\midrule
slope $b$ & 7.20 & 7.14 & 6.90 to 7.38 \\
intercept $a$ & 18.08 & 18.02 & 17.90 to 18.14 \\
$\rho$ for the mean gain of $+1.95$ & 1.31 & 1.31 & 1.30 to 1.33 \\
largest cost of perfect hints, share of the 480 pass & 29\% & 29\% & 28 to 31\% \\
frontier at a cost of 0.8125 (480 canvas and pre-pass) & 16.59 & 16.54 & 16.43 to 16.65 \\
\bottomrule
\end{tabular}
\end{table}

\section{Algorithm, parameters and implementation}
\label{app:impl}

\paragraph{Cut criterion.} For a node with density $g$ on an axis of length $L$, a cut at $t$ is scored by the reduction
of the squared deviation of $g$ from its mean on each side,
\begin{equation}
  \Delta(t) = E_{[0,L)} - E_{[0,t)} - E_{[t,L)}, \qquad E_I = \sum_{x\in I} \bigl(g(x) - \bar g_I\bigr)^2 ,
  \label{eq:gaincut}
\end{equation}
multiplied by the extent of the node along the other axis. Algorithm~\ref{alg:partition} gives the whole construction.

\begin{algorithm}[htbp]
\caption{Cut-free partition of a frame}
\label{alg:partition}
\begin{algorithmic}[1]
\Require frame size $W\times H$, canvas size $w\times h$, hints $\mathcal{B}$ with small hints
$\mathcal{B}_s \subseteq \mathcal{B}$, dilation $\gamma$
\State stack $\gets \{(R = [0,W)\times[0,H),\; Q = [0,w)\times[0,h),\; \text{depth } 0)\}$; pieces $\gets \emptyset$
\While{stack is not empty}
  \State pop $(R, Q, d)$
  \State admissible cuts $C_a$ on each axis $a$: grid positions not strictly inside any box of $\mathcal{B}$ that
         intersects $R$, dilated by $\gamma$
  \If{$d = 12$, or no box of $\mathcal{B}_s$ (extended by half its size) intersects $R$, or no cut in $C_x \cup C_y$
      has a positive score}
    \State add $(R, Q)$ to pieces
  \Else
    \State split $R$ at the cut $t$ with the highest score by Eq.~\eqref{eq:gaincut}, with $g$ from
           Eq.~\eqref{eq:density}
    \State split $Q$ on the same axis at $\sum_{x<t} g(x)$; push both children with depth $d+1$
  \EndIf
\EndWhile
\State \Return pieces $\{(R_i, Q_i)\}$
\end{algorithmic}
\end{algorithm}

\paragraph{Parameters.} A hint is small below $32^2$ native pixels. The saliency is smoothed with a Gaussian of 8 px.
Cuts lie on a 4-pixel grid and leave at least 16 px on each side. The maximum depth is 12. Detections with a
confidence of at least 0.1 serve as hints. The dilation $\gamma$ is 0 for exact hints and 8 px for own detections unless
stated otherwise. All values were fixed on training images, from geometry and before the first accuracy number.

\paragraph{Statistics of the partition.} Of the 548 validation frames 524 contain a small hint. On the 480 canvas the
10th to 90th percentile of the magnification of small objects is 1.11 to 2.16. One in five of the other objects is
compressed by more than 5\%. On the 640 canvas the medians are 55 pieces and magnifications of 1.46 and 1.16.

\paragraph{Reference and fast implementation.} The main tables were computed with an exact area filter for the canvas
(about 200 ms per frame) and an iterative inverse for the boxes (48 ms). In the fast version the canvas rectangles are
snapped to whole pixels, so that one library resize per piece produces the canvas (3.7 ms), and each edge of a box is
mapped through the inverse of the piece that contains its midpoint (2.4 ms), which is exact for a box inside one piece.
Table~\ref{tab:deploy} compares the two. The closed-form inverse is more accurate near seams. We noticed this after
the validation results were known, so the main tables keep the iterative inverse and the lower figures. The faster canvas
needs a model trained on snapped canvases; that model reaches 16.47 AP with exact hints, above the registered threshold
of 16.00. Times are for one desktop CPU core. The detector pass was timed on a desktop GPU with TensorRT in half
precision: 1.45 ms at $384\times640$, 1.46 at $544\times960$ and 1.67 at $736\times1280$.

\begin{table}[htbp]
\centering\small
\caption{Exact and fast geometry on VisDrone-DET val, cut-free 480 models, AP (uniform: 13.94). The last two rows use the
model trained on snapped canvases. Own detections are displaced by 8 px, $\gamma = 8$.}
\label{tab:deploy}
\begin{tabular}{llrr}
\toprule
hints & canvas & iterative inverse & closed-form inverse \\
\midrule
exact & exact filter & 15.78 & 16.30 \\
exact & resize per piece & 15.72 & 16.21 \\
own detections & exact filter & 15.28 & 15.41 \\
own detections & resize per piece & 15.12 & 15.25 \\
\midrule
exact & resize per piece, snapped & 15.95 & 16.47 \\
own detections & resize per piece, snapped & 15.45 & 15.58 \\
\bottomrule
\end{tabular}
\end{table}

\section{Integrity law in detail}
\label{app:objects}

\paragraph{Measurement.} Tearing is measured on a $3\times3$ grid of cells inside the box of the object: it counts as
torn when the magnifications of two cells differ by more than a factor of two. Table~\ref{tab:objects} gives the numbers
behind Fig.~\ref{fig:integrity}.

\begin{table}[htbp]
\centering\small
\caption{Recall at IoU 0.5 by object size (at a 960-pixel long side) for the uniform 480 model and for the cut-free 480
model over 20 hint variants. Intact objects are split by magnification relative to the uniform canvas.}
\label{tab:objects}
\begin{tabular}{lrrrrrrrr}
\toprule
 & & \multicolumn{5}{c}{intact, magnification} & \multicolumn{2}{c}{torn} \\
size, px & uniform & $<0.75$ & 0.75 to 1.1 & 1.1 to 1.5 & 1.5 to 2 & $\ge 2$ & recall & objects \\
\midrule
0 to 12 & 0.244 & 0.001 & 0.157 & 0.295 & 0.473 & 0.564 & 0.086 & 18\,018 \\
12 to 24 & 0.575 & 0.081 & 0.471 & 0.626 & 0.727 & 0.787 & 0.175 & 23\,436 \\
24 to 48 & 0.772 & 0.463 & 0.749 & 0.799 & 0.787 & 0.779 & 0.282 & 11\,827 \\
48 to 96 & 0.872 & 0.770 & 0.878 & 0.876 & 0.830 & & 0.425 & 3\,386 \\
$\ge 96$ & 0.885 & 0.925 & 0.896 & 0.885 & & & 0.459 & 255 \\
\bottomrule
\end{tabular}
\end{table}

\paragraph{Exchange rate.} The logistic model has a coefficient $b_{\ln}$ for the logarithm of the magnification and
$b_{\mathrm{torn}}$ for tearing, so one tear equals a magnification by $\exp(-b_{\mathrm{torn}}/b_{\ln})$. The bootstrap
draws whole images, with all their objects in all variants, 1000 times (Table~\ref{tab:boot}). Within one fit the rate is
stable; between the full set of variants and a subset of five it moves from 4 to 6. For objects of 24 to 96 px, which
hardly gain from magnification, the same ratio is 17 to 28 with intervals from 11 to 67: no realistic magnification
makes up for a tear.

\begin{table}[htbp]
\centering\small
\caption{Logistic model of recall for objects under 24 px, with 95\% intervals from a bootstrap over the 548 validation
images. The five variants are exact hints with and without dilation and own detections displaced by 0, 8 and 16 px with
dilation.}
\label{tab:boot}
\setlength{\tabcolsep}{3.5pt}
\begin{tabular}{lrrlll}
\toprule
training canvases, hint variants & pairs & torn & $b_{\ln}$ & $b_{\mathrm{torn}}$ & rate \\
\midrule
exact hints, 20 & 542\,160 & 41\,454 & 2.13 (2.05, 2.22) & $-3.04$ ($-3.11$, $-2.96$) & 4.2 (4.0, 4.3) \\
exact hints, 5 & 135\,540 & 4\,022 & 2.08 (1.95, 2.20) & $-3.69$ ($-3.87$, $-3.51$) & 5.9 (5.3, 6.6) \\
imperfect hints, 5 & 135\,540 & 4\,022 & 2.04 (1.92, 2.16) & $-3.75$ ($-3.94$, $-3.58$) & 6.3 (5.6, 7.1) \\
snapped, exact hints, 5 & 135\,540 & 4\,015 & 2.09 (1.98, 2.21) & $-3.70$ ($-3.89$, $-3.53$) & 5.9 (5.3, 6.6) \\
snapped, imperfect hints, 5 & 135\,540 & 4\,015 & 2.01 (1.88, 2.12) & $-3.63$ ($-3.82$, $-3.46$) & 6.1 (5.5, 6.9) \\
\bottomrule
\end{tabular}
\end{table}

\paragraph{From objects to runs.} Over the 20 variants the share of torn objects correlates with AP ($-0.68$) and the mean
magnification of small objects does not ($-0.04$). A linear model of AP on these two numbers is weak (cross-validated
$R^2$ of 0.32), so we state the law for objects and not as a predictor of AP.

\section{Hints in detail}
\label{app:hints}

\paragraph{Recall.} Table~\ref{tab:breakeven} gives the measured gain $G(r)$ and the bound of
Eq.~\eqref{eq:breakeven}. By linear interpolation the gain changes sign near a recall of 0.44 for the partition and 0.42
for the magnifier. Retraining the detector on the hints of the 320-pixel pre-pass changes $D$ only from $-2.33$ to
$-2.20$.

\begin{table}[htbp]
\centering\small
\caption{Gain at a 480 canvas when only a share of the exact small hints is kept, and the largest cost of a source of
hints that still pays off, in units of a 640-pixel detector pass.}
\label{tab:breakeven}
\begin{tabular}{lrrrr}
\toprule
recall of small-object hints & 1.00 & 0.75 & 0.50 & 0.25 \\
\midrule
cut-free pieces, gain $G(r)$ & $+1.84$ & $+1.26$ & $+0.30$ & $-0.89$ \\
\quad largest cost & 0.164 & 0.108 & 0.024 & none \\
separable magnifier, gain $G(r)$ & $+1.40$ & $+1.08$ & $+0.60$ & $-1.24$ \\
\quad largest cost & 0.121 & 0.091 & 0.049 & none \\
\bottomrule
\end{tabular}
\end{table}

\paragraph{Displacement.} Table~\ref{tab:motion} gives the runs behind Fig.~\ref{fig:hints}b. AP75 falls first when cuts
cross real objects. With own detections and no displacement, dilation lowers the share of torn objects from 10.5\% to
5.8\%. At 32 px the gain that is left comes from medium objects only.

\begin{table}[htbp]
\centering\small
\caption{Own detections displaced by $d$ px as hints, cut-free 480 model, seed 0 (uniform: 13.94 AP). $\gamma$: dilation
of the protected zone. The first row differs from the $+0.81$ of Table~\ref{tab:allocators} only in that hint boxes
thinner than one pixel are discarded.}
\label{tab:motion}
\begin{tabular}{rrrrrrr}
\toprule
$d$, px & $\gamma$, px & AP & $D$ & AP75 & APs & APm \\
\midrule
0 & 0 & 14.68 & $+0.74$ & 13.86 & 9.12 & 19.58 \\
4 & 0 & 14.71 & $+0.77$ & 13.94 & 9.09 & 19.75 \\
8 & 0 & 14.06 & $+0.12$ & 12.99 & 8.70 & 18.53 \\
16 & 0 & 13.49 & $-0.45$ & 12.37 & 8.00 & 18.56 \\
32 & 0 & 12.13 & $-1.81$ & 10.98 & 6.65 & 17.15 \\
\midrule
0 & 8 & 15.30 & $+1.36$ & 14.77 & 8.94 & 21.48 \\
8 & 8 & 15.28 & $+1.34$ & 14.50 & 9.09 & 21.11 \\
16 & 16 & 14.86 & $+0.92$ & 13.83 & 8.15 & 21.62 \\
32 & 32 & 14.21 & $+0.27$ & 13.28 & 7.25 & 21.01 \\
\midrule
\multicolumn{2}{l}{exact hints, $\gamma = 0$} & 15.78 & $+1.84$ & 14.61 & 10.48 & 20.32 \\
\multicolumn{2}{l}{exact hints, $\gamma = 8$} & 15.81 & $+1.87$ & 15.07 & 9.26 & 21.85 \\
\bottomrule
\end{tabular}
\end{table}

\paragraph{Closed loop.} With $\gamma = 8$ passes 0 to 4 give 12.79, 15.19, 15.20, 15.28 and 15.12 AP (seed 0; uniform
model: 13.94, exact hints: 15.81). Hints cover 40\% of the small objects after the uniform pass and 48 to 50\%
afterwards. Keeping old hints until a new detection replaces them ends at the same 15.12. A confidence threshold of 0.03
instead of 0.1 raises the number of boxes from 95 to 247 per image; they claim 29\% of the frame instead of 15\%, and no
pass exceeds 14.63.

\paragraph{Training on imperfect hints.} For this model 30\% of the small hints were hidden in training, the rest were
shifted by up to 8 px, and the zone was dilated by 8 px. The registered criterion was a gain of 0.3 AP over the model
trained on exact hints at $d = 8$, $\gamma = 8$, that is 15.58; it reached 15.52. A second attempt on snapped canvases
missed the criterion too (15.48 against 15.58 for exact hints).

\section{Warps learned inside the detector}
\label{app:warps}

Frames are reduced to a long side of 960, and the warp produces a canvas of half that size. Both warps start from the
uniform map and are driven by a small backbone on a thumbnail, which costs about 0.07 of a 640-pixel pass. The
\emph{field} predicts displacements on a coarse grid. The \emph{tree} has a depth of 6 or 8, and every node predicts its
cut and the canvas share of its first child. The loss is the detection loss plus a zoom loss on the canvas area of every
ground-truth box, and for the tree a penalty on cuts that cross a box. The \emph{constant} target asks every box for
twice the uniform area; the \emph{size} target asks small boxes for up to four times the uniform area and lets large
ones shrink. The detection gradient into the warp was stopped, because with a detector pretrained on uniform canvases it
is 15 to 50 times stronger than the zoom gradient and opposed to it.

\begin{table}[htbp]
\centering\small
\caption{Learned warps on VisDrone-DET val, one value per seed. $D$ is taken against the uniform control of the same
protocol (14.68 AP), moved along the frontier by the cost of the warp. Frozen: the warp is fixed for the last ten epochs.
Three further runs are omitted: one with a bug that kept the warp uniform and two shortened ones.}
\label{tab:warps}
\begin{tabular}{lllll}
\toprule
map & target & seeds & AP & $D$ \\
\midrule
tree, depth 6 & constant & 0, 1 & 13.35, 14.60 & $-2.18$, $-0.93$ \\
tree, depth 6, no cut penalty & constant & 0 & 12.97 & $-2.56$ \\
field & constant & 0, 1 & 12.58, 12.86 & $-2.92$, $-2.64$ \\
\midrule
tree, depth 8 & size & 0, 1 & 7.50, 10.57 & $-8.10$, $-5.03$ \\
field & size & 0, 1 & 11.07, 10.68 & $-4.43$, $-4.82$ \\
tree, depth 6 & size & 0, 1, 2 & 13.61, 13.10, 11.75 & $-1.92$, $-2.43$, $-3.78$ \\
tree, depth 6, frozen & size & 2, 3, 4 & 12.88, 12.34, 12.71 & $-2.65$, $-3.19$, $-2.82$ \\
\bottomrule
\end{tabular}
\end{table}

Under the constant target the tree is better than the field in both seeds (Table~\ref{tab:warps}). Both find more tiny
objects than the uniform control (recall below 16 px rises from 0.27 to 0.30, with the size target to 0.37) and lose the
localisation of larger ones (recall at IoU 0.75 for 32 to 96 px falls from 0.58 to about 0.51). One configuration, the
tree of depth 6 with the size target, was above the frontier of APs in its first seed ($+1.13$). A repetition registered
in advance failed (mean $-0.35$ APs over six runs), so the first result was a lucky initialisation. Across nine runs the
share of torn objects of 48 to 96 px and AP have a Spearman correlation of magnitude 0.90, in line with the integrity
law.

\section{Tiling}
\label{app:tiles}

A pass at 640 pixels scores tiles of 128 px on a 1280-pixel version of the frame. The $K$ best tiles are cut out with a
margin and processed by the same detector in one batch; their detections replace the small coarse ones
(Table~\ref{tab:tiles}). Nothing is retrained. The registered criterion, at least 0.5 AP above a uniform 960 pass without
being slower, is met by no configuration. Against the uniform passes interpolated in $\ln c$, the configurations lie
between $-5.7$ and $+0.4$ AP; the few above zero use a margin and at most six tiles.

\begin{table}[htbp]
\centering\small
\caption{Tiling on VisDrone-DET val: AP and, in parentheses, cost relative to a 640 pass. Uniform passes of the same
checkpoint: 18.28 AP at 640, 22.13 at 960 (2.25) and 23.03 at 1280 (4.0).}
\label{tab:tiles}
\begin{tabular}{rrrr}
\toprule
tiles $K$ & no margin & margin of 16 px & margin of 32 px \\
\midrule
4 & 17.74 (1.27) & 20.14 (1.42) & 20.87 (1.60) \\
6 & 16.93 (1.40) & 20.16 (1.62) & 21.37 (1.90) \\
8 & 16.20 (1.53) & 20.06 (1.83) & 21.53 (2.20) \\
12 & 15.34 (1.79) & 19.85 (2.24) & 21.85 (2.78) \\
\bottomrule
\end{tabular}
\end{table}

\section{Annotated video}
\label{app:video}

\paragraph{Protocol.} The validation part of VisDrone-VID has 114\,132 scored objects. Frames are reduced to a long side of
1400 px, close to the native size of most VisDrone-DET images; at this size 43\% of the objects are small. The canvas is
480. Both models were trained on VisDrone-DET only, and the cut-free model uses the fast geometry of
Appendix~\ref{app:impl}. Hints are the detections of the previous frame, moved by a global estimate of the camera motion.
The reading was registered before the first number: a loop with $\gamma = 8$ at or below the uniform model means that the
gain does not transfer. We had predicted $+0.5$ to $+1.3$ AP for the loop and $+1.0$ to $+2.0$ for exact hints. Both
predictions failed (Table~\ref{tab:vid}). A dilation of 16 px brings the loop to the level of the uniform model, but this
value was selected on the same data. The test part of VisDrone-VID was not used.

\begin{table}[htbp]
\centering\small
\caption{VisDrone-VID val, 480 canvas, 2846 frames. Recall: share of small objects covered by a hint.}
\label{tab:vid}
\begin{tabular}{llrrrrrr}
\toprule
model & hints & AP & APs & APm & APl & $D$ & recall \\
\midrule
uniform & none & 15.06 & 2.24 & 19.77 & 39.71 & 0 & \\
cut-free & none (uniform canvas) & 14.32 & 2.27 & 18.69 & 45.62 & $-0.74$ & \\
cut-free & exact, current frame & 15.00 & 4.72 & 18.40 & 42.35 & $-0.06$ & 1.00 \\
cut-free & previous frame, $\gamma = 0$ & 12.58 & 3.62 & 16.38 & 37.96 & $-2.48$ & 0.62 \\
cut-free & previous frame, $\gamma = 8$ (registered) & 14.09 & 3.51 & 18.24 & 42.60 & $-0.97$ & 0.64 \\
cut-free & previous frame, $\gamma = 16$ & 15.06 & 3.46 & 19.22 & 44.29 & $0.00$ & 0.64 \\
\bottomrule
\end{tabular}
\end{table}

\paragraph{By sequence.} This split was made after the pooled result was known (Table~\ref{tab:vidseq}). With exact hints
the cut-free model is ahead in five of the seven sequences. The pooled result is dominated by the sequence with the
largest objects, where the cut-free model loses 10 AP on the uniform canvas, without any hints: a difference between two
fine-tuned models and not an effect of the sampler. A registered repetition with three seeds was stopped after five of
its eight runs, and we draw no conclusion from it. With the group edges of Table~\ref{tab:sizemix} (shares
of 0.57 and 0.76), 1621 of the 2846 frames and 78\% of the objects fall in the first group, where 33\% of the objects are
small. As on the still images, about one in five of the larger objects shrinks (22\%, on every eighth frame).

\begin{table}[htbp]
\centering\small
\caption{VisDrone-VID val by sequence: AP of the uniform model and the difference to it of the cut-free model. Small:
share of objects below $32^2$ px.}
\label{tab:vidseq}
\begin{tabular}{lrrrrrrr}
\toprule
sequence & frames & small & uniform & no hints & exact hints & loop, $\gamma = 8$ & loop, $\gamma = 16$ \\
\midrule
uav0000086 & 464 & 0.29 & 8.42 & $-1.38$ & $-1.08$ & $-1.05$ & $-0.56$ \\
uav0000117 & 349 & 0.44 & 11.59 & $+0.26$ & $+1.08$ & $-0.15$ & $+1.07$ \\
uav0000137 & 233 & 0.30 & 17.38 & $+0.17$ & $+0.42$ & $+0.22$ & $+0.46$ \\
uav0000182 & 363 & 0.49 & 9.87 & $-0.69$ & $+0.88$ & $+0.49$ & $+0.79$ \\
uav0000268 & 978 & 0.84 & 7.28 & $-1.13$ & $+2.57$ & $+1.39$ & $+1.34$ \\
uav0000305 & 184 & 0.26 & 28.43 & $-10.03$ & $-7.69$ & $-11.05$ & $-9.37$ \\
uav0000339 & 275 & 0.45 & 17.69 & $+3.08$ & $+0.09$ & $+0.01$ & $+0.81$ \\
\bottomrule
\end{tabular}
\end{table}

\section{Tablets in detail}
\label{app:pharma}

\paragraph{Loop.} Passes 1 to 3 of the closed loop give 84.27, 83.86 and 84.28 AP at 320 (exact hints: 83.82) and 89.74,
89.75 and 89.61 at 480 (89.69). A frame without hints costs 0.73 and 0.60 AP relative to the uniform model.

\paragraph{By share of small tablets\posthoc.} The gain does not need a majority of small tablets
(Table~\ref{tab:pharmashare}). Where there are none, the sampler is uniform resizing and the cut-free model loses 0.5 AP.

\begin{table}[htbp]
\centering\small
\caption{Tablets by the share of small ones in the frame. Gain $D$ with exact hints, mean of three paired seeds. Shrunk
as in Table~\ref{tab:pharma}.}
\label{tab:pharmashare}
\begin{tabular}{lrrrrrr}
\toprule
 & & & \multicolumn{2}{c}{canvas 320} & \multicolumn{2}{c}{canvas 480} \\
validation frames & images & small tablets & shrunk & $D$ & shrunk & $D$ \\
\midrule
no small tablet & 103 & 0\% & 0\% & $-0.54$ & 0\% & $-0.48$ \\
fewer small & 39 & 25\% & 6\% & $+6.02$ & 0\% & $+2.45$ \\
more small & 40 & 89\% & 15\% & $+7.55$ & 10\% & $+2.33$ \\
\midrule
all & 182 & 26\% & & $+2.88$ & & $+0.89$ \\
\bottomrule
\end{tabular}
\end{table}

\begin{figure}[htbp]
\centering
\includegraphics[width=0.8\linewidth]{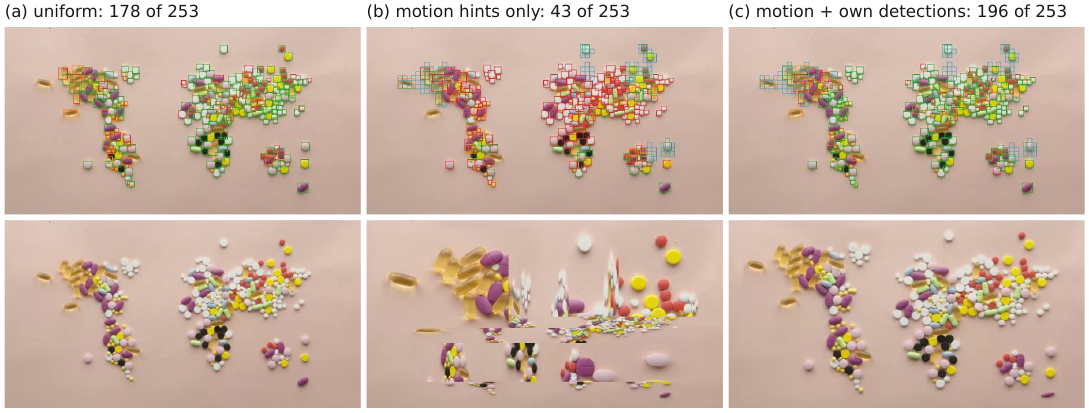}
\caption{One frame of the clip under (a) uniform resizing, (b) the partition hinted by motion alone and (c) hinted by
motion and the previous detections. Top: detections against the reference (green found, red missed, orange not in the
reference; blue cells mark motion). Bottom: the canvas that the detector receives.}
\label{fig:video}
\end{figure}

\paragraph{Clip.} We ran the 320 models, without adaptation, on a 17-second stock clip\footnote{Pexels video 7432019,
$4096\times2160$, 516 frames, free licence.} in which about 250 loose tablets are rearranged in front of a static camera.
The working frame has a long side of 1920 and the canvas 640. There is no ground truth; the reference is the base
detector on the 1920-pixel frame, so the numbers measure agreement with a pass that costs nine times more. Uniform
resizing recovers 68.4\% of the reference detections. Hints from motion alone recover 56.8\%: tablets that stand still
receive no hint and are compressed (Fig.~\ref{fig:video}). The model's own detections on the previous frame recover
73.5\%, and with motion added 74.9\%. A hint has to cover the objects that matter, not the pixels that change.

